# LLM–Human Agreement in AES: A Meta-Analysis of Studies Using TOEFL11

Hongli Li[1], Che-Han Chen[2], Chiho Young-Johnson[2], Soyoung Lim[2], Yali Feng[3], and Kevin Fan[4]

[1] Department of Educational Policy Studies, Georgia State University
[2] Department of Applied Linguistics and ESL, Georgia State University
[3] Department of Modern Languages, University of Mississippi
[4] Johns Creek High School

Correspondence: hli24@gsu.edu

## Abstract

Reported agreement between large language model (LLM) scores and human ratings in automated essay scoring (AES) varies substantially across studies, which differ in educational contexts, writing tasks, datasets, scoring rubrics, prompting strategies, model types, and agreement metrics, etc. To improve comparability, this meta-analysis focused on studies using the TOEFL11 corpus and reporting quadratic weighted kappa (QWK). A systematic search of published and unpublished studies from January 2022 to August 2026 identified 12 eligible studies contributing 91 QWK estimates, of which 89 were retained after excluding two outliers. A three-level meta-analysis yielded a pooled QWK of .572, with substantial heterogeneity both between and within studies. Moderator analyses indicated that fine-tuning, adaptation procedures, and newer-generation models were significantly associated with higher agreement, whereas chain-of-thought prompting was associated with lower agreement. Implications for automated essay scoring, limitations, and future research directions are discussed.

## Introduction

Automated essay scoring (AES) refers to automatically assigning a score to an essay in a way that approximates or complements human judgment (Dikli, 2006; Shermis & Burstein, 2013). It has evolved substantially over the past several decades. Early systems such as Project Essay Grade (PEG; Page, 1966) and e-rater (Attali & Burstein, 2006) relied on handcrafted linguistic features and statistical models trained on large collections of human-scored essays.

These feature-based AES models have demonstrated good consistency with human ratings, but they often struggle to generalize across different writing contexts or genres (Deane, 2013; Williamson et al., 2012). More recently, transformer-based models, such as BERT (Bidirectional Encoder Representations from Transformers, Devlin et al., 2019) and DeBERTa (Decoding-enhanced BERT with disentangled attention, He et al., 2021), have provided contextual language representations that can be applied to AES. However, these approaches typically require substantial technical expertise, task-specific training, and large labeled datasets.

The emergence of large language models (LLMs), including GPT, Claude, Gemini, and Llama, has generated renewed interest in AES because these models can evaluate writing through natural language prompting without task-specific training. In the past several years, many studies have examined the extent to which LLM-generated scores agree with human ratings. Huang et al. (2025) reviewed 29 studies of LLMs in automated writing evaluation. Their search focused heavily on studies using large, publicly available datasets. Li et al. (2025) conducted a systematic synthesis of 65 published and unpublished studies on LLM-based essay scoring published between January 2022 and August 2025. Both qualitative reviews showed the potential of LLM-based AES and the substantial variability in reported agreement between LLMs and human raters. The following literature review focuses on factors associated with LLM–human agreement.

# Literature Review

## *Model Generation and Accessibility*

One potential source of variability in LLM–human scoring agreement is the choice of LLM, particularly its generation and accessibility. Comparisons across LLMs suggest that newer-generation models may produce stronger scoring performance than earlier versions. For example, Pack et al. (2024) compared PaLM 2, Claude 2, GPT-3.5, and GPT-4 using the same set of English language learner essays and found that GPT-4 demonstrated the strongest overall scoring performance. Similarly, Tang et al. (2024) reported that GPT-4 outperformed GPT-3.5 and Claude 2 in scoring accuracy under the prompting conditions examined.

Model accessibility may also contribute to variability in scoring performance. Huang et al. (2025) distinguished proprietary models, such as GPT and Claude, from open or open-source models, such as Llama and Mistral, which differ in their transparency, availability, and degree of user control. However, evidence concerning their relative scoring performance remains mixed. Seßler et al. (2025) found that proprietary GPT models showed greater internal consistency and aligned more closely with teacher ratings than Llama 3 and Mistral. In contrast, Oketch et al. (2025) reported that, under few-shot assessment conditions, open models such as Llama 3 and Qwen2.5 performed comparably to GPT-4 in essay scoring. These findings suggest that both model generation and accessibility may explain some variability in LLM-based scoring.

## *Zero-Shot and Few-Shot Prompting*

Prompting strategy represents another potentially important source of variability in LLM-based scoring. In zero-shot scoring, the model assigns scores without access to scored exemplars, although the prompt may still contain task instructions and a scoring rubric (DeVore, 2025). Few-shot prompting, on the other hand, additionally supplies a small set of human-scored responses that can serve as reference points for interpreting score categories (Huang et al., 2025).

Direct comparisons generally, but not uniformly, favor exemplar-based prompting. Yancey et al. (2023) found that GPT-4 approached the performance of a conventional automated writing evaluation system when calibration examples were provided. Similarly, Poole and Coss (2024) found that a two-shot prompt incorporating benchmark essays achieved the strongest agreement with human ratings among ten prompt designs. Kim (2025) also examined the effects of rubric detail, scoring rationales, and scored examples on GPT-4's essay scoring performance. The prompting condition combining a detailed rubric, a request for scoring rationales, and scored examples demonstrated the best overall performance among the prompting strategies examined. However, this finding does not isolate the contribution of few-shot examples. DeVore (2025) found that adding examples did not consistently improve written proficiency classification. Similarly, Liu, Lu, and Qi (2025) found no clear advantage of few-shot over zero-shot prompting in scoring TOEFL argumentative writing. Thus, few-shot prompting may improve LLM-based scoring under some conditions, but its effectiveness may depend on the model, selection of examples, and assessment task.

### *Fine-Tuning*

With fine-tuning, the LLM is trained on a large dataset of essays with corresponding human-assigned scores, allowing it to learn patterns associated with specific scoring criteria (Huang et al., 2025). Because fine-tuned LLMs are adapted to the targeted scoring context, their scoring performance is generally expected to improve. For example, Johnsi and Kumar (2025) fine-tuned Llama 3 using labeled essays from the Automated Student Assessment Prize (ASAP) dataset and reported higher agreement with human scores than a baseline model. Liu, Lu, and Qi (2025) compared six GPT-based AES approaches and reported that fine-tuned GPT models consistently outperformed non-fine-tuned GPT models. Wang and Gayed (2026) found that fine-tuned GPT-3.5 models achieved substantially higher agreement with human ratings than their non-fine-tuned GPT-3.5 counterparts and GPT-4. Interestingly, fine-tuning on essays from two writing prompts did not improve performance compared with fine-tuning on a single prompt. Despite its potential benefits, fine-tuning requires substantial computational resources and labeled training data, which may limit its practical application in educational settings (Huang et al., 2025). It is also unclear whether the improvements can generalize across writing tasks or prompts.

## Adaptation

In the context of LLM-based essay scoring, adaptation procedures can involve parameter-efficient model adaptation or auxiliary scoring mechanisms that modify how scoring judgments are generated, structured, calibrated, or converted into final scores. Researchers have adopted a wide range of adaptation methods to improve LLM–human agreement. For example, Gayed (2026a) used Low-Rank Adaptation (LoRA), which trains a relatively small set of additional parameters rather than updating the entire model, to adapt Gemma 3 and Llama 3 models for rubric-based essay scoring. The study found that the smaller adapted Gemma model achieved higher agreement with human ratings than the larger adapted Llama model.

Other adaptation methods leave the underlying LLM largely unchanged but modify how it performs the scoring task. Harada et al. (2025), for instance, used a “reflect-and-revise” procedure in which the scoring rubric was iteratively reviewed and refined before being applied. The refined rubrics improved QWK by as much as .19 on TOEFL11 and .47 on ASAP compared with the original rubrics. Similarly, S. Lee et al. (2024) used Multi-Trait Specialization, which asked the LLM to evaluate separate writing traits rather than make a single overall judgment and then combined these trait-level evaluations into a final score. This approach consistently outperformed direct holistic scoring across the models and both the TOEFL11 and ASAP datasets. Other researchers have incorporated procedures that transform or calibrate the models’ judgments. For example, Karim et al. (2025) generated sets of plausible score categories to represent prediction uncertainty. This approach primarily addressed uncertainty calibration rather than demonstrating improvements in point-score agreement with human ratings. Zuo et al. (2026) proposed Masked Cloze Scoring, a training-free approach that inferred essay scores using masked word predictions and relative essay length rather than asking the LLM to assign scores directly. This approach outperformed conventional zero-shot scoring methods on TOEFL11 and ASAP, although it performed less well than a previously developed pairwise comparison-based approach, LCES (Shibata & Miyamura, 2025), on TOEFL11. These adaptation procedures differ in their mechanisms, and may therefore have different implications for LLM–human agreement, scoring consistency, and uncertainty in score assignments.

### *Chain-of-Thought Prompting*

Chain-of-thought (CoT) prompting represents a different approach in which the LLM is instructed to generate intermediate reasoning before assigning a score, potentially to improve interpretability and consistency of scoring (Huang et al., 2025). In principle, this procedure may encourage the model to consider the scoring criteria more explicitly, but empirical evidence does not show a consistent improvement in scoring performance. DeVore (2025) found that several zero-shot, one-shot, and few-shot CoT conditions generally reduced the accuracy and consistency of written proficiency classifications. Only one few-shot CoT condition, involving adapted proficiency guidelines for Mandarin texts, consistently improved performance. Similarly, Yoshida (2025a) found little difference between CoT and non-CoT prompting under closely comparable conditions.

Results from other studies are more difficult to interpret because CoT was confounded with additional methodological differences. In Wang and Gayed (2024), CoT conditions had lower QWK than the non-COT conditions, but the non-COT conditions were fine-tuned, creating a fine-tuning confound. Zuo et al. (2026) similarly applied CoT in their baseline and Multi-Trait Specialization conditions, whereas their non-CoT conditions used Masked Cloze Scoring. Consequently, the observed differences may reflect model choice, scoring procedures, or other implementation characteristics rather than CoT itself. Therefore, more controlled comparisons that hold these other factors constant are needed to determine whether generating intermediate reasoning has an independent effect on LLM-based scoring.

### ***Broader Study Design and Reporting Practices***

Beyond the LLM-related factors discussed above, differences in study design, assessment context, and reporting practices may also contribute to variability in reported LLM–human agreement. Li et al. (2025) discussed a broader range of potentially relevant characteristics, including students’ educational levels, whether the essays were written in the students’ first or second language, the language of the essays, whether the writing tasks assessed language learning or content-area knowledge, and whether analytic or holistic scoring rubrics were used. Studies also differed in how LLM–human correspondence was quantified, using indices such as quadratic weighted kappa (QWK), Pearson’s $r$, Spearman’s $\rho$, intraclass correlation coefficient (ICC), generalizability coefficients, and root mean squared error (RMSE). In addition, studies varied in whether they reported the highest value, an average, or a range of results across scoring conditions.

Such heterogeneity makes it difficult to determine whether differences in reported agreement reflect the characteristics of LLMs or differences in assessment contexts and evaluation procedures. To address some of these challenges, the present meta-analysis focuses on studies using the TOEFL11 corpus and QWK as a common measure of LLM–human agreement. By focusing on a common writing corpus and agreement metric, the study seeks to improve comparability across studies while examining how LLM generation, accessibility, prompting strategies, fine-tuning, and other adaptation procedures are associated with LLM–human agreement.

## The Present Study

TOEFL11 (Blanchard et al., 2013) is a widely used benchmark dataset comprising 12,100 essays produced in response to the independent writing task of the TOEFL iBT. The essays were collected in 2006 and 2007 from test takers representing 11 first-language backgrounds, with 1,100 essays sampled from each language group and distributed as evenly as possible across eight retired writing prompts. In the original operational assessment, the essays were evaluated by trained human raters using the five-point TOEFL writing scale. For inclusion in the released corpus, the individual human ratings were first combined and then collapsed into three proficiency categories: low for combined scores from 1.0 to 2.0, medium for scores from 2.5 to 3.5, and high for scores from 4.0 to 5.0. Thus, although the original ratings were assigned using a five-point scale, the gold-standard labels available in TOEFL11—and consequently used to evaluate LLM-generated scores—are the three proficiency categories of low, medium, and high.

QWK estimates chance-corrected agreement for ordinal ratings and applies quadratic weights to penalize larger discrepancies more heavily, making it well-suited for essay scoring contexts where score distances are meaningful (Fleiss & Cohen, 1973; Landis & Koch, 1977). The present meta-analysis synthesizes QWK estimates across studies and examines the extent to which model and study characteristics explain variability in LLM–human agreement. Specifically, this meta-analysis aims to address two research questions:

1) What is the overall level of agreement between LLM-generated scores and human ratings in automated essay scoring studies using the TOEFL11 dataset?

2) To what extent do model and study characteristics explain variability in LLM–human agreement?

# Methods

This meta-analysis followed the Preferred Reporting Items for Systematic Reviews and Meta-Analyses (PRISMA) 2020 guidelines (Page et al., 2021) to promote transparent documentation of the search, screening, and synthesis procedures.

## *Eligibility of Studies*

Studies were included in this synthesis if they met the following criteria:

a) The study appeared between January 1, 2022 and August 31, 2026. We chose this time frame because LLMs only became widely accessible to researchers after late 2022, following the public release of ChatGPT.

b) The study used an LLM to score essays from the TOEFL11 corpus. For this meta-analysis, LLMs refer broadly to transformer-based generative models such as ChatGPT, Gemini, Claude, Llama, and similar systems.

c) The study reported quadratic weighted kappa (QWK) between LLM-generated and human-assigned scores.

d) The study was written in English, either published or unpublished, including journal articles, conference papers, technical reports, and preprints.

## *Searching and Screening*

The search was conducted in three rounds. The first round drew on the broader systematic search reported in Li et al. (2025). In August 2025, we conducted a comprehensive search across multiple databases, including ERIC, APA PsycINFO, Web of Science, ProQuest Central, IEEE Xplore, and arXiv, yielding 291 records. The search query used was (essay or writing) AND ("language model*" or LLM or GPT or ChatGPT or "Generative AI") AND (agreement or correlation or consistency or reliability or concordance). The search syntax was adapted as necessary for each database. A hand search of Google Scholar and reference list screening (e.g., Huang et al., 2025) further added 18 records, resulting in a total of 309 records. After removing 61 duplicates, we screened the titles and abstracts of 248 records. A total of 142 records were excluded, mostly because they did not address automated essay scoring. The remaining 106 full-text reports were further assessed for eligibility. Among these, 41 were excluded, mostly because they did not report quantitative correspondence between LLM-generated scores and human-assigned ratings. This process resulted in 65 studies eligible for the broader synthesis reported in Li et al. (2025). We then applied the two additional inclusion requirements of the present meta-analysis: use of the TOEFL11 corpus and reporting of QWK. Of the 65 studies, 59 did not meet one or both requirements. Therefore, the first round of searching and screening produced six studies eligible for the present meta-analysis (S. Lee et al., 2024; Liu, Lu, & Qi, 2025; Liu, Qi, & Lu, 2025; Wang et al., 2024; Yeung, 2025; Yoshida, 2024).

Two update searches were subsequently conducted to identify newly available studies. In April 2026, we repeated the search procedures and supplemented the original search terms with targeted searches using “TOEFL11” and “QWK.” This update identified four additional eligible studies (Harada et al., 2025; Karim et al., 2025; Yoshida, 2025a; Yoshida, 2025b). A final update conducted in August 2026 identified two additional studies (Gayed, 2026b; Zuo et al., 2026). Across the three search rounds, 12 studies met all inclusion criteria and were included in the meta-analysis.

### *Coding Procedures*

Drawing on previous reviews of AES (e.g., Huang et al., 2025; Shi & Aryadoust, 2024), the six-member research team designed a structured framework for data extraction. The framework covered two broad domains: the methodological and contextual characteristics of each study and the statistics reported for correspondence between LLM-generated scores and human ratings. Before formal coding began, all team members applied a preliminary version of the framework to a sample of studies, compared their interpretations, and revised the categories and coding instructions through several calibration sessions. Rather than calculating a formal coefficient of inter-coder reliability, the team ensured consistency through this repeated calibration process and consensus-based reconciliation. During the main coding phase, five researchers divided the studies and completed the initial coding independently. The first author coded all included studies to verify the initial coding. Coding differences were reviewed collectively, and final decisions were made by consensus.

Variables coded included model generation (older versus newer models), model accessibility (open-source versus closed-source), few-shot prompting, chain-of-thought prompting, fine-tuning, and adaptation procedures.

### *Data Analysis Procedures*

Because many studies reported multiple QWK values, effect sizes were nested within studies. Therefore, as shown in Equation 1, a three-level meta-analysis (Van den Noortgate et al., 2013) was conducted using the R package *metafor* (Viechtbauer, 2010). The model accounted for sampling variability (Level 1), variation among effect sizes within studies (Level 2), and variation between studies (Level 3). Variance components were estimated using restricted maximum likelihood (REML). In addition, QWK values were transformed using Fisher's z transformation before meta-analysis. The pooled estimates and 95% confidence intervals were then back-transformed to the original QWK scale for interpretation. A 95% prediction interval was also calculated to describe the range of underlying agreement levels that might be observed in a comparable future study.

$$z_{ij} = \beta_0 + u_j + v_{ij} + e_{ij} \tag{1}$$

where:

$z_{ij}$= Fisher's z-transformed effect size $i$ in study $j$

$\beta_0$ = overall mean effect size (pooled Fisher's z value)

$u_j$ = between-study random effect,

$v_{ij}$ = within-study random effect,

$e_{ij}$ =sampling error.

As shown in Equation 2, moderator analyses were conducted using mixed-effects meta-regression models to examine the associations of study and model characteristics with agreement levels. Moderators were first examined individually in separate models and then entered simultaneously to assess their unique contributions while controlling for the effects of other moderators.

$$\begin{aligned} z_{ij} = {} & \beta_0 + \beta_1(\textit{Newer LLMs}_{ij}) + \beta_2(\textit{Closed-source LLMs}_{ij}) + \beta_3(\textit{Few-shot}_{ij}) + \\ & \beta_4(\textit{Chain of thought}_{ij}) + \beta_5(\textit{Fine-tuning}_{ij}) + \beta_6(\textit{Adaptation}_{ij}) + u_j + v_{ij} + e_{ij} \end{aligned} \tag{2}$$

# Results

## *Characteristics of the Studies*

In total, 12 studies were included in this meta-analysis. As shown in Table 1, three studies appeared in 2024, seven in 2025, and two in 2026. Most studies had first authors affiliated with institutions in East Asia: six were affiliated with institutions in China and five with institutions in Japan, while one was affiliated with an institution in the United Kingdom. The first authors represented several disciplinary backgrounds, including language-related fields such as linguistics, applied linguistics, and English language teaching ($n = 4$); computer and information science ($n = 4$); educational technology ($n = 3$); and systems innovation and engineering ($n = 1$). The document types comprised six conference papers, three arXiv preprints, and three journal articles. The studies also examined a wide range of LLMs. OpenAI models, including GPT-3.5, GPT-4, and their variants, were the most frequently examined and appeared in 10 of the 12 studies. Other models included Llama, Gemini, Qwen, Gemma, Claude, Mistral, and Phi.

We also coded a series of characteristics corresponding to each of the 91 effect sizes (i.e., QWK values). As shown in Table 2, newer-generation LLMs were used in 74 effect sizes, compared with 17 involving older-generation models. Closed-source models accounted for 60 effect sizes, whereas open-source models accounted for 31. Zero-shot prompting was more common than few-shot prompting (70 vs. 21 estimates). The use of chain-of-thought prompting was more evenly distributed, with 51 effect sizes obtained without CoT and 40 obtained with CoT. Fine-tuning was used in only 7 effect sizes, compared with 84 without fine-tuning. Additional adaptation procedures were used in 24 effect sizes and were absent from the remaining 67.

**Table 1**
*Studies Included in the Meta-Analysis*

| Study | Year | Country of $1^{st}$ author | field of $1^{st}$ author | Document type | Models used |
| --- | --- | --- | --- | --- | --- |
| Gayed (2026b) | 2026 | Japan | Linguistics | arXiv preprint | Gemma 3 |
| Harada et al. (2025) | 2025 | Japan | System innovation/Engineering | arXiv preprint | GPT-4.1, GPT-5-mini, Gemini-2.5-Flash, Gemini-2.5-Pro, Qwen-3-Next |
| Karim et al. (2025) | 2025 | UK | Computer science | arXiv preprint | Llama 3 8B, Qwen-2.5 3B |
| S. Lee et al. (2024) | 2024 | China | Computer science | Conference paper | GPT-3.5, Llama 2, Mistral 7B |
| Liu, Lu, & Qi (2025) | 2025 | China | Applied linguistics | Journal | GPT-3.5, GPT-4 |
| Liu, Qi, & Lu (2025) | 2025 | China | Applied linguistics | Journal | GPT-3.5 |
| Wang et al. (2024) | 2024 | China | Computer science | Conference paper | GPT-3.5, GPT-4, Llama 3 |
| Yeung (2025) | 2025 | China | English language teaching | Conference paper | GPT-4 |
| Yoshida (2024) | 2024 | Japan | Educational technology | Conference paper | GPT-4, GPT-3.5 |
| Yoshida (2025a) | 2025 | Japan | Educational technology | Conference paper | GPT-4o-mini, o3-mini, o4-mini |
| Yoshida (2025b) | 2025 | Japan | Educational technology | Conference paper | Llama 3 70B, Claude 3.5 Haiku, GPT-4o-mini, Gemini 1.5 Flash |
| Zuo et al. (2026) | 2026 | China | Computer science and information science | Journal | Phi-4-mini, Llama 3.1, Qwen2.5, Qwen3, GPT-4o-mini |

**Table 2**
*Frequencies of Effect Sizes by Coded LLM and Scoring Characteristics*

| Variable | Coding scheme/interpretation | Category | Frequency of the effect sizes |
| --- | --- | --- | --- |
| Model generation | Whether the model belonged to an earlier or more recent generation of LLMs | Older-generation: GPT-3.5, Llama 2 | 17 |
| | | Newer-generation: GPT-4 family (GPT-4, GPT-4.1, GPT-4o-mini), GPT-5-mini, o3-mini/o4-mini, Claude 3.5 Haiku, Gemini 1.5/2.5, Llama 3/3.1/3.3, Gemma 3, Phi-4-mini, Mistral 7B, and Qwen 2.5/3 models | 74 |
| Model accessibility | Whether the model was proprietary/closed-source or publicly available/open-source | Closed-source: OpenAI GPT and o-series models, Claude, and Gemini | 60 |
| | | Open-source: Llama, Gemma, Mistral, Phi, and Qwen family | 31 |
| Zero vs. few shot | Whether the LLM received example essays or scoring examples before rating (i.e., few shot) | Zero shot | 70 |
| | | Few shot | 21 |
| Chain of thought (CoT) | Whether the LLM was explicitly prompted to generate reasoning steps before assigning scores | No | 51 |
| | | Yes | 40 |
| Fine tuning | Whether the LLM was fine-tuned or additionally trained for the AES task | No | 84 |
| | | Yes | 7 |
| Adaptation | Whether additional adaptation procedures or auxiliary pipelines were used beyond direct scoring | No | 67 |
| | | Yes | 24 |

*Note*. Frequencies are based on the 91 extracted effect sizes before excluding the two outliers. The primary meta-analytic models included 89 effect sizes.

### ***Pooled Mean QWK Values***

The 12 studies yielded 91 QWK effect sizes. Two effect sizes, .025 in S. Lee et al. (2024) and .040 in Liu, Lu, and Qi (2025), were identified as extreme outliers with absolute z scores exceeding 3.0 (Viechtbauer & Cheung, 2010). Therefore, they were excluded from the primary analysis. The final dataset included 89 effect sizes from 12 studies. The intercept-only three-level meta-analytic model yielded an overall pooled QWK of .572, with a 95% confidence interval of [.503, .633]. This indicates that the overall mean agreement between LLM-generated scores and human ratings on TOEFL11 essays is moderate. In addition, the 95% prediction interval ranged from .214 to .794. This indicates substantial variation in the underlying agreement levels that might be observed across comparable future studies.

Figure 1 (see Appendix) presents a forest plot of 89 effect sizes from 12 studies after excluding two extreme outliers. Points represent individual effect-size estimates, and horizontal lines indicate 95% confidence intervals. The vertical dashed line represents the pooled estimate from the intercept-only three-level meta-analysis. Individual effect sizes varied considerably both across and within studies. The estimated between-study variance was 0.0173, while the within-study variance was 0.0194. The heterogeneity was distributed relatively evenly between studies (47.1%) and within studies (52.9%).

### ***Moderator Analysis***

To address Research Question 2, a three-level meta-regression was conducted to examine whether LLM and scoring characteristics explained variability in LLM–human agreement. Predictors were first examined individually and then entered simultaneously into the full moderator model. Because the estimated coefficients and significance levels were generally similar across the individual and full models, results from the full model are reported in Table 3.

**Table 3**
*Moderator Effects on LLM–Human Agreement*

| Predictor | Estimate ($\beta$ on z scale) | *SE* | $t$ | $df$ | $p$ | 95% CI |
| --- | --- | --- | --- | --- | --- | --- |
| Intercept | 0.418 | 0.068 | 6.113 | 5 | .002** | [0.242, 0.593] |
| Newer LLMs (vs. Older LLMs) | 0.102 | 0.048 | 2.132 | 82 | .036* | [0.007, 0.197] |
| Closed-source LLMs (vs. Open-source LLMs) | 0.057 | 0.031 | 1.827 | 82 | .071 | [−0.005, 0.119] |
| Few-shot (vs. Zero-shot) | 0.071 | 0.036 | 1.937 | 82 | .056 | [−0.002, 0.143] |
| Chain of thought (vs. None) | −0.091 | 0.034 | −2.695 | 82 | .009** | [−0.158, −0.024] |
| Fine-tuning (vs. None) | 0.322 | 0.068 | 4.772 | 82 | < .001*** | [0.188, 0.456] |
| Adaptation (vs. None) | 0.202 | 0.035 | 5.713 | 82 | < .001*** | [0.132, 0.272] |

*Note.* $\beta$ = regression coefficient on the Fisher's z scale; *SE* = standard error; CI = confidence interval. * $p < .05$. ** $p < .01$. *** $p < .001$.

Regarding model characteristics, newer-generation LLMs demonstrated significantly higher agreement with human raters than older-generation LLMs ($\beta = 0.102$, $SE = 0.048$, $p = .036$). Closed-source LLMs also showed somewhat higher agreement than open-source LLMs, although this difference was not statistically significant ($\beta = 0.057$, $SE = 0.031$, $p = .071$).

Several prompting and model-adaptation approaches were associated with LLM–human agreement. Fine-tuning showed the largest positive coefficient ($\beta = 0.322$, $SE = 0.068$, $p < .001$), and additional adaptation procedures were also positively associated with agreement ($\beta = 0.202$, $SE = 0.035$, $p < .001$). Few-shot prompting appeared to be associated with higher LLM–human agreement than zero-shot prompting; however, this association was not significant ($\beta = 0.071$, $SE = 0.036$, $p = .056$). In contrast, chain-of-thought prompting was significantly associated with lower agreement ($\beta = -0.091$, $SE = 0.034$, $p = .009$).

Altogether, the omnibus test indicated that the moderators were jointly significant in explaining variation in LLM–human agreement, $F(6, 82) = 13.63$, $p < .001$. Compared with the intercept-only model, between-study variance decreased from 0.0173 to 0.0139, a 19.53% reduction, while within-study variance decreased from 0.0194 to 0.0096, a 50.41% reduction. This suggests that the moderators were associated with a greater proportional reduction in within-study variance than in between-study variance. However, significant residual heterogeneity remained, $Q_e(82) = 4917.57$, $p < .001$, suggesting that additional factors may contribute to variation in LLM–human agreement.

# Discussion

## *RQ1: What is the Overall Level of Agreement Between LLM and Human Ratings Using the TOEFL11 Dataset?*

The pooled QWK across the 89 effect sizes was .572, with a 95% confidence interval of [.503, .633]. Following the guidelines of Altman (1991), adapted from Landis and Koch (1977), QWK values below .20 indicate poor agreement; .21–.40, fair agreement; .41–.60, moderate agreement; .61–.80, good agreement; and .81–1.00, very good agreement. Thus, the pooled QWK of .572 falls within the moderate agreement range. Ramineni et al. (2012) described a QWK of .70 as the preferred level of agreement between automated and human scores. Using this benchmark, as shown in Figure 1, the majority of agreement estimates reported across the 12 studies fell below .70. Nevertheless, some studies (e.g., Gayed, 2026b; Liu, Lu, & Qi, 2025; Yoshida, 2024) reported agreement above this benchmark under certain scoring conditions. This suggests that LLMs can achieve relatively high levels of agreement with human raters under certain conditions.

Our findings are generally consistent with previous research syntheses. For example, Li et al. (2025) reviewed 65 studies examining agreement between LLM-generated scores and human ratings. Their qualitative synthesis indicated that the reported QWK values ranged from 0 to .97, with the majority of values exceeding .30, while most Pearson and Spearman correlations ranged from .50 to .80. Based on these findings, the authors concluded that LLMs showed promise for automated scoring. Similarly, Huang et al. (2025) reached a comparable conclusion regarding the potential of LLMs for automated scoring. More recently, Alghamdi and Alghizzi (2026) reported moderate human–LLM score correspondence in L2 assessment, with a pooled Pearson correlation of .66 based on three directly comparable studies. Although Pearson correlations are not directly comparable with QWK, their findings provide additional quantitative evidence that LLM-generated scores can show meaningful correspondence with human ratings. The pooled QWK of .572 observed in the present meta-analysis provides quantitative evidence consistent with these earlier qualitative syntheses.

### *RQ2: To What Extent Do Model and Study Characteristics Explain Variability in LLM–Human Agreement?*

An important finding of this study is that LLM–human agreement in automated essay scoring is highly condition-dependent. The agreement varies with the model selected and how the model is implemented for the scoring task. First, newer-generation LLMs showed significantly higher agreement with human raters than older-generation models. This finding is consistent with the rapid improvement in LLM capabilities and suggests that advances in model architecture and training may translate into improved automated scoring performance (e.g., Pack et al., 2024; Tang et al., 2024). However, closed-source LLMs showed somewhat higher agreement with human raters than open-source LLMs, although the difference was not statistically significant. The present findings therefore do not provide sufficient evidence for a systematic advantage of closed-source models, consistent with the mixed evidence in previous studies (Oketch et al., 2025; Seßler et al., 2025).

In addition to the model being selected, how the model is configured and applied to the scoring task also matters. Fine-tuning showed a particularly strong positive association with LLM–human agreement. General-purpose LLMs are not necessarily optimized for scoring all types of essays. Fine-tuning with task-specific essays may allow the model to learn more directly how scores are assigned within a particular assessment context, thereby improving alignment with human judgments. This interpretation is also consistent with Huang et al. (2026), who found that a fine-tuned GPT-4o configuration achieved the closest alignment to human–human agreement among the scoring approaches they examined. However, because relatively few effect sizes involved fine-tuning, this finding should be interpreted with caution and examined in further studies.

Few-shot prompting was also positively associated with LLM–human agreement, although not statistically significant. Providing examples is an established component of human rater training, where benchmark or exemplar responses can help raters understand how scoring criteria are applied to actual responses (Weigle, 1994; Wendler et al., 2019). Research has also shown that training with scored responses and feedback can improve rating reliability, while the selection of anchor papers can affect raters’ scores (Attali, 2016; Osborn Popp et al., 2009). Few-shot examples may serve a similar function for LLMs by demonstrating how the scoring rubric should be applied to specific essays, although the underlying processes differ from human rater training. Given the nonsignificant association observed in the present study, further research is needed to determine whether and under what conditions few-shot prompting improves LLM–human agreement.

Adaptation procedures were also positively associated with LLM–human agreement. Compared with direct LLM scoring without additional adaptation, scoring approaches incorporating auxiliary procedures or specialized scoring pipelines tended to show higher agreement with human ratings. Importantly, adaptation does not necessarily require modifying the underlying model; rather, improvements may also be achieved by designing a more structured scoring pipeline around the LLM. This finding is consistent with previous studies, which have reported improvements through different adaptation mechanisms, including comparative judgment combined with Bradley-Terry modeling (Kim & Jo, 2024) and Masked Cloze scoring (Zuo et al., 2026). These findings suggest that LLM-human agreement may be improved by restructuring how scoring judgments are generated and converted into final scores. Nevertheless, the positive association should be interpreted cautiously because the adaptation category encompassed a heterogeneous set of procedures. These included the use of LoRA-adapted model (Gayed, 2026b); iterative rubric refinement (Harada et al., 2025) and Multi-Trait Specialization (S. Lee et al., 2024), which restructure the scoring process; and uncertainty calibration through conformal prediction (Karim et al., 2025). These different technical mechanisms may therefore produce different levels of agreement with human ratings and scoring consistency.

The present meta-analysis found that chain-of-thought (CoT) prompting was negatively associated with LLM–human agreement. Although Wei et al. (2022) demonstrated the benefits of CoT prompting for arithmetic and reasoning tasks, our findings suggest that requiring an LLM to generate intermediate reasoning before assigning a score does not necessarily improve agreement with human ratings. For example, G.-G. Lee et al. (2024) found that adding CoT to zero-shot prompts slightly decreased GPT-4's QWK for two science assessment items, although agreement increased for another item. However, when CoT was combined with task context and scoring rubrics, GPT-4 yielded higher agreement than when CoT was used alone. Similarly, using the International Corpus Network of Asian Learners of English (ICNALE) corpus, DeVore (2025) found that several CoT conditions in Gemini 1.0 Pro reduced the accuracy and consistency of written proficiency classifications compared with non-CoT conditions. However, improved performance was found when CoT was coupled with few-shot conditions. To summarize, these findings suggest that the effectiveness of CoT may depend on the assessment context and how it is implemented alongside other prompting techniques.

The negative association observed in the present meta-analysis should also be interpreted cautiously because CoT was not always examined independently of other scoring procedures. For example, in Zuo et al. (2026) and S. Lee et al. (2024), CoT was used in the baseline (Vanilla) conditions, whereas alternative scoring approaches also differed in other methodological features. Therefore, differences in LLM–human agreement across these conditions may reflect differences in the overall scoring approaches rather than the presence or absence of CoT alone.

The observed negative association should thus not be interpreted as evidence that CoT inherently reduces LLM–human agreement. Rather, it indicates that CoT, as implemented in the studies included in this meta-analysis, was associated with lower LLM–human agreement. Future research should directly compare CoT and non-CoT conditions while holding other factors constant to isolate the contribution of CoT to scoring agreement.

## Implications, Limitations, and Future Research

This meta-analysis provides one of the first quantitative syntheses of LLM–human agreement in AES under relatively controlled conditions. By focusing on studies using the TOEFL11 corpus and QWK as a common agreement metric, the analysis reduces many sources of heterogeneity that have limited previous syntheses. The results indicate that LLMs achieved moderate agreement with human raters but generally fell below commonly cited benchmarks for operational automated scoring (Ramineni et al., 2012). Furthermore, LLM–human agreement was positively associated with newer LLMs, fine-tuning, and adaptation procedures, whereas CoT prompting was associated with lower agreement. However, these findings should be interpreted as associations based on a limited number of studies rather than causal effects.

The study has a few limitations. First, the scope of the study was intentionally narrow. To improve comparability across studies, we restricted the analysis to studies using the TOEFL11 corpus and reporting QWK as an agreement measure. Consequently, only 12 studies met the inclusion criteria. Although this restriction reduced variability attributable to many other sources, the relatively small number of studies limits the generalizability of the findings. The results may not extend to other writing corpora, essay genres, languages, or educational contexts.

Second, the coding of LLM scoring conditions necessarily simplified some complex and heterogeneous practices. For example, prompting strategies, fine-tuning, and other adaptation procedures were coded into relatively broad categories to permit moderator analyses. In practice, studies varied considerably in how these approaches were implemented. Even within the same category, differences in prompt content, number and selection of examples, training data, model parameters, and other implementation details may influence scoring performance. Thus, the moderator variables examined in this study may not fully capture the complexity of LLM-based scoring conditions.

Finally, the rapid evolution of LLM technology presents an inherent challenge for research synthesis in this area. New models and versions are released frequently, and approaches to prompting, adaptation, and automated essay scoring continue to develop. Future research should therefore treat this meta-analysis as an evolving synthesis. We plan to continuously update the meta-analysis as new LLMs and automated essay scoring studies become available. Future extensions will also broaden the scope beyond TOEFL11 to include additional datasets, essay genres, rating scales, languages, and educational contexts.

Figure 1. Forest Plot of QWK Estimates

| Effect size | Study | QWK [95% CI] |
|---|---|---|
| ES 1 | **Gayed (2026b)** | 0.702 [0.693, 0.711] |
| ES 2 | **Harada et al. (2025)** | 0.640 [0.604, 0.674] |
| ES 3 | | 0.550 [0.507, 0.590] |
| ES 4 | | 0.640 [0.604, 0.674] |
| ES 5 | | 0.580 [0.539, 0.618] |
| ES 6 | | 0.590 [0.550, 0.627] |
| ES 7 | | 0.580 [0.539, 0.618] |
| ES 8 | | 0.570 [0.529, 0.609] |
| ES 9 | | 0.650 [0.615, 0.683] |
| ES 10 | | 0.560 [0.518, 0.599] |
| ES 11 | | 0.410 [0.360, 0.458] |
| ES 12 | **Karim et al. (2025)** | 0.700 [0.676, 0.723] |
| ES 13 | | 0.690 [0.665, 0.713] |
| ES 14 | **Lee et al. (2024)** | 0.526 [0.482, 0.567] |
| ES 15 | | 0.462 [0.414, 0.507] |
| ES 16 | | 0.567 [0.526, 0.606] |
| ES 17 | | 0.587 [0.547, 0.624] |
| ES 18 | | 0.275 [0.219, 0.329] |
| ES 19 | | 0.238 [0.181, 0.293] |
| ES 20 | | 0.375 [0.323, 0.425] |
| ES 21 | **Liu et al. (2025a)** | 0.530 [0.404, 0.636] |
| ES 22 | | 0.650 [0.547, 0.734] |
| ES 23 | | 0.670 [0.571, 0.750] |
| ES 24 | | 0.810 [0.747, 0.859] |
| ES 25 | | 0.810 [0.747, 0.859] |
| ES 26 | **Liu et al. (2025b)** | 0.660 [0.621, 0.696] |
| ES 27 | **Wang et al. (2024)** | 0.408 [0.358, 0.456] |
| ES 28 | | 0.314 [0.260, 0.366] |
| ES 29 | | 0.592 [0.552, 0.629] |
| ES 30 | | 0.380 [0.328, 0.429] |
| ES 31 | | 0.477 [0.430, 0.521] |
| ES 32 | | 0.297 [0.242, 0.350] |
| ES 33 | | 0.441 [0.392, 0.487] |
| ES 34 | | 0.390 [0.339, 0.439] |
| ES 35 | | 0.562 [0.520, 0.601] |
| ES 36 | **Yeung (2025)** | 0.571 [0.479, 0.650] |
| ES 37 | **Yoshida (2024)** | 0.417 [0.205, 0.592] |
| ES 38 | | 0.556 [0.372, 0.698] |
| ES 39 | | 0.566 [0.385, 0.705] |
| ES 40 | | 0.741 [0.615, 0.830] |
| ES 41 | | 0.582 [0.405, 0.717] |
| ES 42 | | 0.643 [0.483, 0.761] |

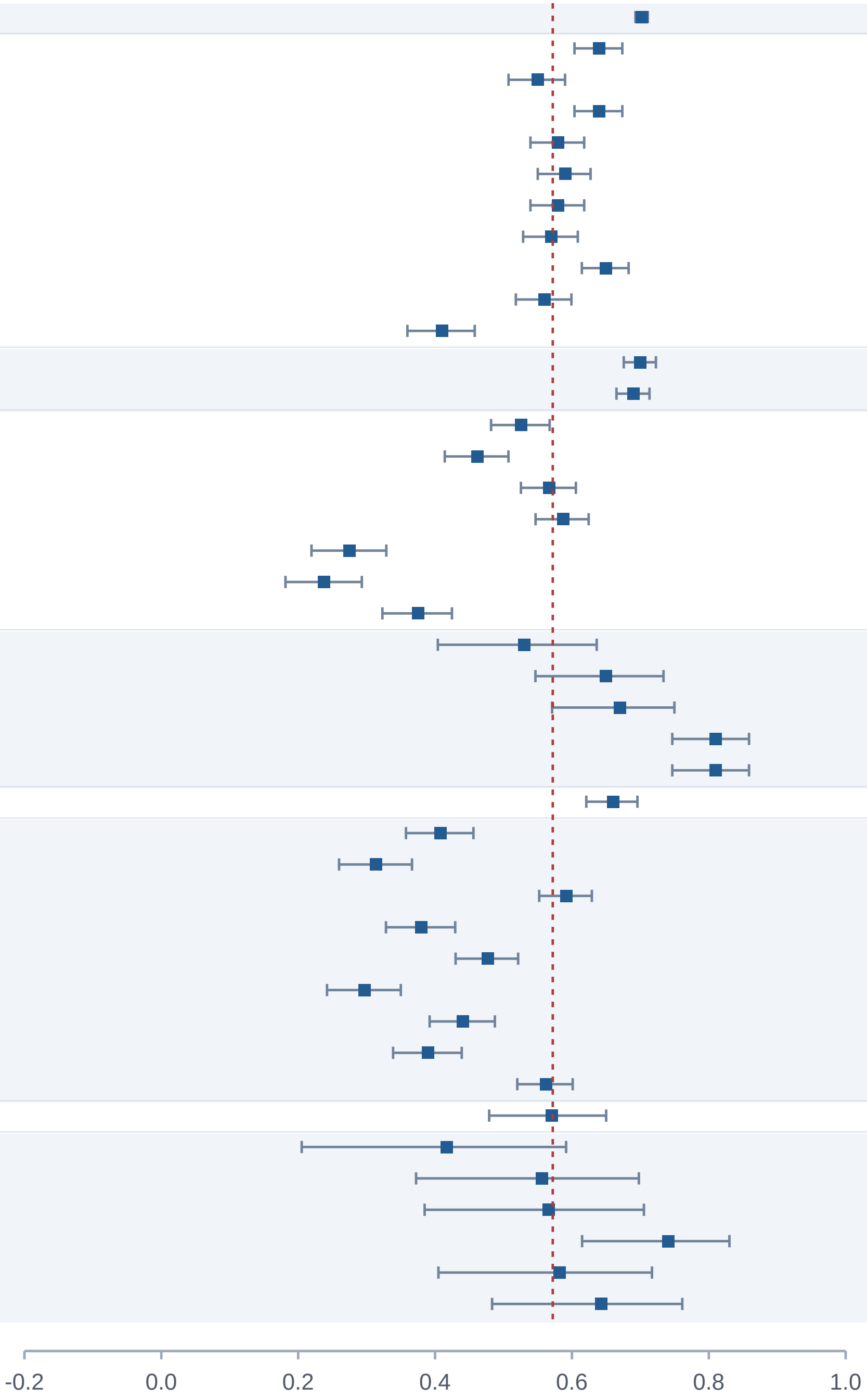

| Effect size | Study | QWK [95% CI] |
| --- | --- | --- |
| ES 43 | **Yoshida (2025a)** | 0.440 [0.426, 0.454] |
| ES 44 | | 0.460 [0.446, 0.474] |
| ES 45 | | 0.442 [0.428, 0.456] |
| ES 46 | | 0.447 [0.433, 0.461] |
| ES 47 | | 0.457 [0.443, 0.471] |
| ES 48 | | 0.445 [0.431, 0.459] |
| ES 49 | | 0.628 [0.617, 0.639] |
| ES 50 | | 0.618 [0.607, 0.629] |
| ES 51 | | 0.621 [0.610, 0.632] |
| ES 52 | | 0.539 [0.526, 0.552] |
| ES 53 | | 0.542 [0.529, 0.554] |
| ES 54 | | 0.542 [0.529, 0.554] |
| ES 55 | | 0.536 [0.523, 0.549] |
| ES 56 | | 0.537 [0.524, 0.550] |
| ES 57 | | 0.539 [0.526, 0.552] |
| ES 58 | | 0.595 [0.583, 0.606] |
| ES 59 | | 0.575 [0.563, 0.587] |
| ES 60 | | 0.555 [0.543, 0.567] |
| ES 61 | **Yoshida (2025b)** | 0.550 [0.537, 0.562] |
| ES 62 | | 0.580 [0.568, 0.592] |
| ES 63 | | 0.590 [0.578, 0.601] |
| ES 64 | | 0.570 [0.558, 0.582] |
| ES 65 | | 0.530 [0.517, 0.543] |
| ES 66 | | 0.370 [0.355, 0.385] |
| ES 67 | | 0.520 [0.507, 0.533] |
| ES 68 | | 0.620 [0.609, 0.631] |
| ES 69 | | 0.610 [0.599, 0.621] |
| ES 70 | | 0.610 [0.599, 0.621] |
| ES 71 | | 0.630 [0.619, 0.641] |
| ES 72 | | 0.630 [0.619, 0.641] |
| ES 73 | **Zuo et al (2026)** | 0.117 [0.067, 0.167] |
| ES 74 | | 0.421 [0.379, 0.462] |
| ES 75 | | 0.480 [0.440, 0.518] |
| ES 76 | | 0.123 [0.073, 0.172] |
| ES 77 | | 0.400 [0.357, 0.442] |
| ES 78 | | 0.506 [0.467, 0.543] |
| ES 79 | | 0.274 [0.227, 0.320] |
| ES 80 | | 0.446 [0.405, 0.486] |
| ES 81 | | 0.590 [0.556, 0.622] |
| ES 82 | | 0.338 [0.292, 0.382] |
| ES 83 | | 0.513 [0.475, 0.549] |
| ES 84 | | 0.583 [0.549, 0.615] |
| ES 85 | | 0.284 [0.237, 0.330] |
| ES 86 | | 0.561 [0.525, 0.595] |
| ES 87 | | 0.577 [0.542, 0.610] |
| ES 88 | | 0.633 [0.602, 0.662] |
| ES 89 | | 0.658 [0.628, 0.686] |

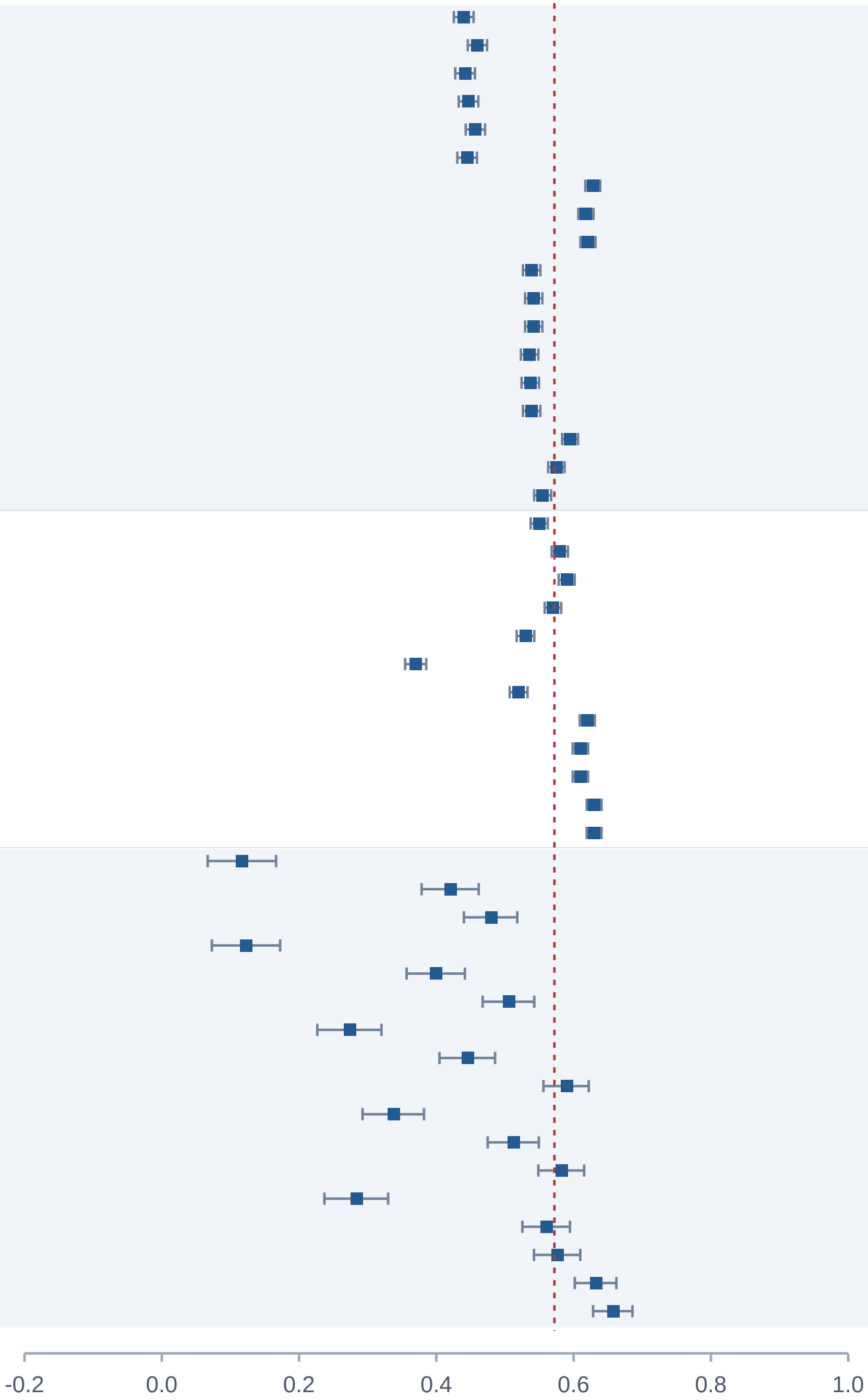